\documentclass[letterpaper]{article} 
\usepackage{aaai2027}  
\usepackage[hyphens]{url}  
\usepackage{graphicx} 
\usepackage{natbib}  
\usepackage{caption} 
\usepackage{amsmath,amssymb,dsfont}
\usepackage{booktabs,array}
\usepackage{multirow}

\newcommand{\gstd}[1]{$^{\pm #1}$}
\title{UniHand2Rob: Contact-Guided Cross-Morphology Latent Space for Unified Hand-to-Robot Dexterous Manipulation}

\author{
    Zixun Jiao\textsuperscript{\rm 1,\rm 2},
    Tianqi Shen\textsuperscript{\rm 4},
    Fuqing Duan\textsuperscript{\rm 1},
    Ning An\textsuperscript{\rm 2,\rm 3}\corresponding
}
\affiliations{
    \textsuperscript{\rm 1}School of Artificial Intelligence, Beijing Normal University\\
    \textsuperscript{\rm 2}Institute of Mining Artificial Intelligence, Chinese Institute of Coal Science\\
    \textsuperscript{\rm 3}State Key Laboratory of Intelligent Coal Mining and Strata Control\\
    \textsuperscript{\rm 4}Department of Computer Science, City University of Hong Kong
}

\begin{document}

\maketitle

\begin{abstract}
Transferring human dexterous manipulation to diverse robot hands is challenging because each morphology needs distinct joint trajectories for the same interaction. Departing from pose-centric transfer, we observe that object motion and temporal contact evolution are more consistent across morphologies than joint trajectories. We propose UniHand2Rob, which factorizes manipulation into a shared object-centric interaction representation and morphology-specific motion realization. The shared representation is a latent space anchored by object motion and contact evolution. HandVAE establishes a reference by projecting human hand parameters, object trajectories, and geometry-derived contact sequences into this space. Morphology-specific RobotVAEs map paired qpos trajectories into the same space and align them with the reference, associating distinct joint motions with a common interaction structure. Within this shared space, CP-Flow generates complete object-centric latent trajectories conditioned on task text, object geometry, prescribed object motion, and contact proposals. RobotVAE decoders then realize them as morphology-specific qpos trajectories. Experiments on three HOI datasets with six trained hand morphologies, seventh-hand adaptation, and execution in simulation and on a real robot validate this factorization through improved motion fidelity and contact preservation.
\end{abstract}

\section{Introduction}

\begin{figure*}[t]
\centering
\includegraphics[width=\textwidth]{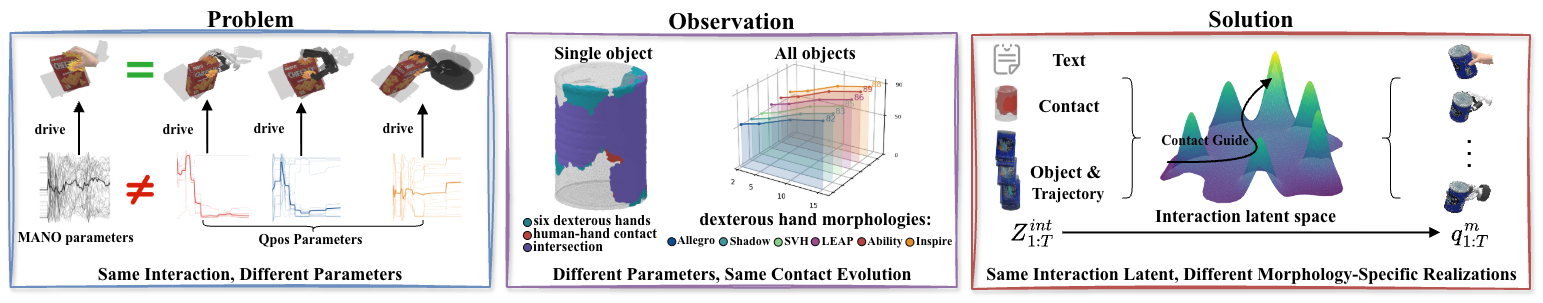}
\caption{
\textbf{Motivation and key insight of UniHand2Rob.}
\textbf{Left:} The same interaction requires different MANO and robot qpos trajectories across hand morphologies.
\textbf{Middle:} In paired retargeting data, human--object contact regions largely cover those of six dexterous hands, revealing shared object-centric contact evolution across morphologies, contact computation is detailed in Sec.~3.2.
\textbf{Right:} UniHand2Rob uses object-centric contact to anchor a morphology-independent interaction latent space, guides a shared latent trajectory through this space with CP-Flow, and decodes it into morphology-specific qpos trajectories.}
\label{fig:motivation}
\vspace{-0.3cm}
\end{figure*}

Cross-morphology dexterous manipulation asks a robot system to realize the same object interaction across different multi-fingered robot hands from human demonstrations. This problem is central to scalable robot learning because human hand-object interaction (HOI) data are easier to collect than robot-specific demonstrations for every hand morphology. Existing systems transfer human demonstrations to a chosen robot hand~\cite{qin2022dexmv,zhang2021dex,qin2023anyteleop} or unify actions through actuator coordinates, tokens, or latent chunks~\cite{xu2023unidexgrasp,yuan2026unidex,jiang2026xlvla,bauer2025lad}. They improve reuse across embodiments, but still make embodiment-specific motion the main transfer target. Here, qpos denotes a robot's generalized-position vector. This signal is hard to unify because robot hands differ in joint topology, degree-of-freedom (DoF) counts, link geometry, and actuation. As shown in Figure~\ref{fig:motivation} (left), the same interaction can therefore require very different qpos trajectories after realization by different robot hands.

The object being manipulated provides a common reference shared by all embodiments.
Our key observation is that the interaction becomes more stable when expressed on the object surface. Paired human demonstrations and their six retargeted robot realizations preserve the prescribed object trajectory, and their contacts concentrate around compatible object regions despite different joint trajectories. In Figure~\ref{fig:motivation} (middle), red denotes accumulated human-hand contact, blue denotes accumulated contact from the six dexterous hands, and purple denotes their intersection. The compatibility curve summarizes the behavior of this trend across the three datasets.
Our analysis reveals a shared interaction structure across hand morphologies. Object motion and contact evolution characterize the interaction, while hand geometry and kinematics determine its embodiment-specific joint-level realization.

To address the mismatch between human-hand motion and robot-hand qpos spaces, we learn a shared interaction latent space from paired human demonstrations and retargeted robot trajectories. HandVAE defines a reference latent from human motion, object trajectory, and geometry-derived contact sequences. Six RobotVAEs align robot qpos latents to the same reference through latent, temporal, and forward-kinematics constraints. This separates object-centric interaction from morphology-specific realization.

To tackle conditional generation in this shared space, we introduce Contact-Proposal Guided Interaction Flow (CP-Flow). CP-Flow maps Gaussian noise to complete interaction latent trajectories under text, object geometry, prescribed object motion, and contact guidance. At inference, a trained contact estimator supplies the object-surface contact proposal, and the chosen robot decoder maps the generated interaction latent to executable qpos. For real-robot deployment, SAM~3D~\cite{sam3dteam2025sam3d} reconstructs object geometry and pose from the first RGB frame before the same inference interface is used on a Unitree G1 with Inspire hand.

Based on this observation, our contributions are:
\begin{itemize}
    \item We design HandVAE and morphology-specific RobotVAEs to encode human-object interactions and robot qpos. Their alignment reveals a shared interaction latent space anchored by object motion and contact evolution.
    \item We propose CP-Flow, a contact-proposal-guided conditional flow that models the temporal development of interactions in shared interaction latent space. It generates complete object-centric latent trajectories from text, object geometry, prescribed object motion, and contact proposals.
    \item Experiments on three datasets cover six trained hand morphologies and adaptation to a seventh. The results validate the central insight of UniHand2Rob, object motion and contact evolution form a shared interaction structure across embodiments.
\end{itemize}

\section{Related Work}
\subsection*{From Human HOI to Robot Retargeting.}
MANO~\cite{romero2017embodied} provides a compact representation of human hands. DexYCB~\cite{chao2021dexycb}, OakInk~\cite{yang2022oakink}, and GRAB~\cite{taheri2020grab} capture human HOI at scale, while HO3D~\cite{hampali2020honnotate} and ContactPose~\cite{brahmbhatt2020contactpose} provide pose and contact annotations. Text2HOI~\cite{cha2024text2hoi} further predicts object-surface contact maps from text and object geometry~\citep{shen2025topology,shen2026search} for HOI generation. To transfer human demonstrations to robot hands, DexMV~\cite{qin2022dexmv}, DexPilot~\cite{handa2022dexpilot}, and Gupta et al.'s soft robotic hand framework~\cite{zhang2021dex} target specific embodiments, whereas DexRetargeting~\cite{qin2023anyteleop} supports multiple morphologies by minimizing fingertip-position error under joint constraints. These methods either model human HOI or produce morphology-specific trajectories for individual hand pairs. UniHand2Rob instead learns the interaction structure shared by human demonstrations and their multiple retargeted robot-hand realizations.

\subsection*{Contact-Guided Cross-Embodiment Representation.}
UniHM~\cite{zhang2026unihm}, our closest prior work, trains a shared VQ-VAE tokenizer and employs a VLM for token generation. LAD~\cite{bauer2025lad}, XL-VLA~\cite{jiang2026xlvla}, UniDex~\cite{yuan2026unidex}, Pose-VLA~\cite{lin2026universal}, CrossDex~\cite{li2024crossdex}, UHAS~\cite{wei2025uhas}, and LEGATO~\cite{he2024legato} explore latent actions, actuator mappings, pose tokens, hand geometry, or tool-centric representations for cross-embodiment transfer. In robot manipulation, GAAF-Dex~\cite{yang2025gaafdex}, AffordVLA~\cite{kong2026affordvla}, Afford-VLA~\cite{wang2026affordvla}, and ContactGraspNet-related methods exploit affordance or contact cues for policy learning and grasp planning. UniHand2Rob differs by using object motion and contact evolution to define a shared object-centric interaction space across morphologies. It applies flow matching~\cite{lipman2023flow} to generate interaction trajectories in this space and retains separate qpos decoders for morphology-specific motion realization.

\section{Methodology}
\label{sec:method}

\subsection{Overview}
\label{sec:overview}

\begin{figure*}[t]
\centering
\includegraphics[width=\textwidth]{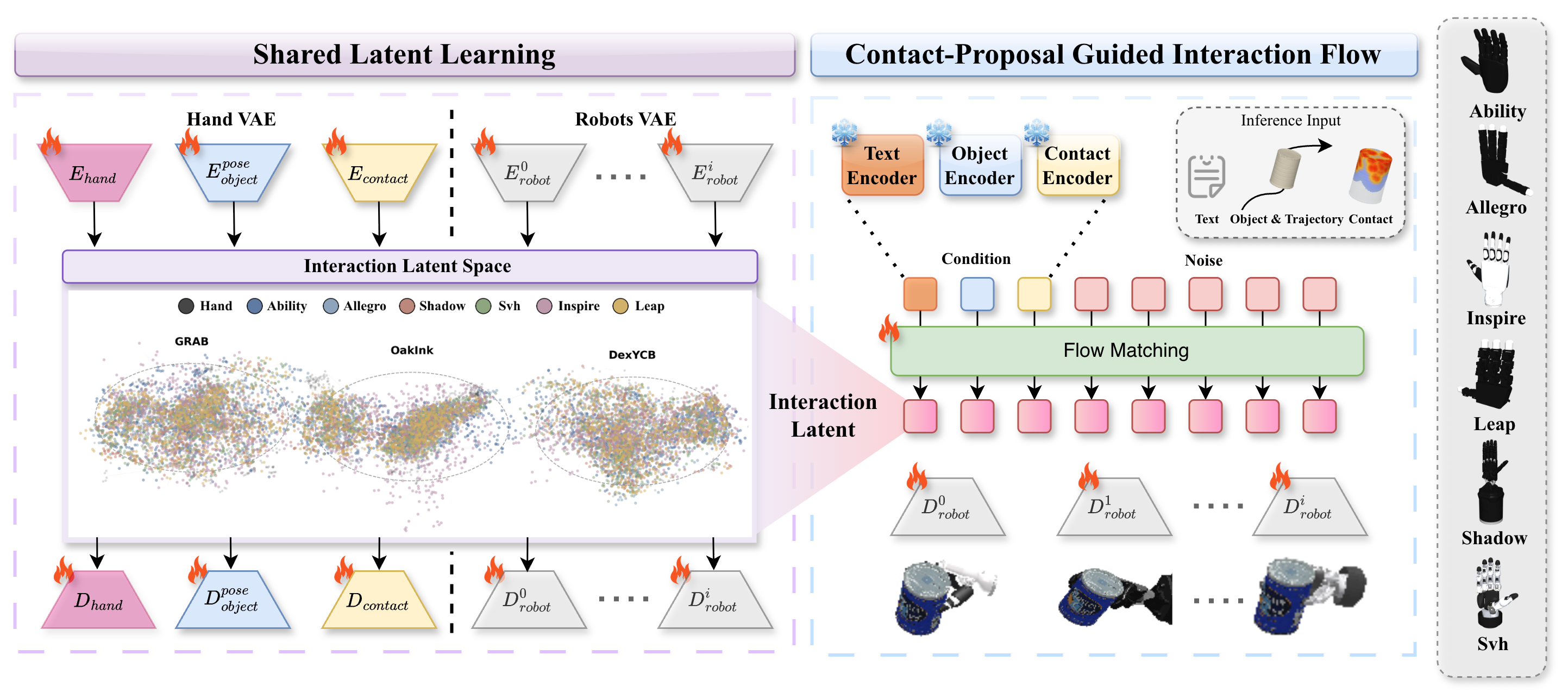}
\caption{\textbf{UniHand2Rob framework.}
\textbf{Left:} HandVAE and morphology-specific RobotVAEs align human-object interactions and paired robot qpos trajectories in a shared latent space anchored by object motion and contact evolution.
\textbf{Right:} CP-Flow generates interaction latents conditioned on text, object geometry, prescribed object motion, and contact proposals, which RobotVAE decoders convert into morphology-specific qpos trajectories.
}
\label{fig:overview}
\end{figure*}

Figure~\ref{fig:overview} formalizes UniHand2Rob as the generate-once, realize-per-morphology pipeline motivated by Figure~\ref{fig:motivation}. Given text, object geometry, prescribed object motion, contact guidance, and a target morphology, the model outputs executable qpos. The left block learns a shared interaction latent, HandVAE uses $E_{\mathrm{hand}}\&D_{\mathrm{hand}}$, $E_{\mathrm{object}}^{\mathrm{pose}}\&D_{\mathrm{object}}^{\mathrm{pose}}$, and $E_{\mathrm{contact}}\&D_{\mathrm{contact}}$, while RobotVAEs use $E_{\mathrm{robot}}^m\&D_{\mathrm{robot}}^m$ for retargeted qpos. The right block uses CP-Flow to predict an interaction latent from text, object, and contact conditions, then decodes it with the selected robot decoder. During real-robot deployment, SAM~3D supplies object geometry and pose from the first RGB observation before the same interface is used for the Unitree G1 with Inspire hand.

Let $M{=}6$ denote the number of robot morphologies. A length-$T$ training sample is
\begin{equation}
\mathcal{X} =
\left(s,\boldsymbol\theta_{1:T},\mathbf t^h_{1:T},\mathbf O_{1:T},
\mathbf P_{\mathrm{obj}},\mathbf C_h,\mathbf D_h,\{\mathbf q_{1:T}^{m}\}_{m=1}^{M}\right),
\end{equation}
where $s$ is the text instruction, $(\boldsymbol\theta_{1:T},\mathbf t^h_{1:T})$ is the MANO hand motion, $\mathbf O_{1:T}$ is the prescribed object pose sequence, and $\mathbf P_{\mathrm{obj}}\in\mathbb{R}^{1024\times 3}$ is the canonical object point cloud. We use $\bar{\mathbf P}_{\mathrm{obj}}$ and $\rho_{\mathrm{obj}}$ for the normalized object points and object scale, and $\mathbf o_{1:T}^{\mathrm{obj}}\in\mathbb{R}^{T\times7}$ for the vectorized object trajectory used by CP-Flow and the contact estimator. The contact terms $\mathbf C_h \in \{0,1\}^{T\times 1024}$ and $\mathbf D_h \in [0,1]^{T\times 1024}$ are the per-frame contact sequence and distance sequence derived from MANO geometry.
The trajectories $\mathbf q_{1:T}^{m}$ are morphology-specific retargeted qpos sequences from DexRetargeting~\cite{qin2023anyteleop}. No robot contact map is used as a generator input.

Let $\mathbf f_{1:T}^{h}$, $\mathbf f_{1:T}^{o}$, and $\mathbf f_{1:T}^{c}$ denote features produced by $E_{\mathrm{hand}}$, $E_{\mathrm{object}}^{\mathrm{pose}}$, and $E_{\mathrm{contact}}$, respectively. They are encoded from hand motion, object pose/points, and $(\mathbf C_h,\mathbf D_h)$. The left half of Figure~\ref{fig:overview} learns the shared space as
\begin{equation}
\begin{aligned}
\mathbf z_{1:T}^{\mathrm{ref}}
&=\bigl[\mathbf f_{1:T}^{h};\mathbf f_{1:T}^{o};\mathbf f_{1:T}^{c}\bigr],\\
\mathbf z_{1:T}^{\mathrm{robot},m}
&=E_{\mathrm{robot}}^m(\mathbf q_{1:T}^{m})
\approx \mathbf z_{1:T}^{\mathrm{ref}} .
\end{aligned}
\end{equation}
The corresponding decoders $D_{\mathrm{hand}}$, $D_{\mathrm{object}}^{\mathrm{pose}}$, $D_{\mathrm{contact}}$, and $D_{\mathrm{robot}}^m$ reconstruct the human, object-pose, contact, and robot-qpos branches. The hand, object-pose, and contact architectures are specified in the supplement.
The right half predicts an interaction latent and realizes it for the selected morphology:
\begin{equation}
\begin{aligned}
\mathbf z_{1:T}^{\mathrm{int}}
&\sim p_\theta(\mathbf z_{1:T}\mid s,\bar{\mathbf P}_{\mathrm{obj}},
\rho_{\mathrm{obj}},\mathbf o_{1:T}^{\mathrm{obj}},\mathbf G),\\
\hat{\mathbf q}_{1:T}^{m}
&=D_{\mathrm{robot}}^{m}(\mathbf z_{1:T}^{\mathrm{int}}),
\end{aligned}
\end{equation}
where $\mathbf G$ denotes contact-map guidance represented on the object surface. In training, $\mathbf G=\mathbf C_h$ is derived from MANO geometry. In inference, no fitted MANO hand is available, so neither $\mathbf C_h$ nor $\mathbf D_h$ is recomputed from MANO geometry. Instead, $\mathbf G=\hat{\mathbf C}_{h}^{\mathrm{prop}}$ is supplied by the trained contact estimator. The distance field $\mathbf D_h$ is a geometry-derived supervision signal for HandVAE, not an input at inference and not an output of the contact estimator. Morphology enters only through $D_{\mathrm{robot}}^{m}$, so the same generated interaction latent can be decoded by different hands.

\subsection{Contact Prior}
\label{sec:contact_analysis}

The contact prior addresses the observation in Figure~\ref{fig:motivation} (middle), joint trajectories change sharply across morphologies, while object-side contact remains concentrated around compatible functional regions. For each frame, the canonical object point cloud $\mathcal{P}^{\mathrm{obj}}=\{\mathbf{p}_i\}_{i=1}^{1024}$ is aligned with the posed MANO hand mesh $\mathcal{V}_t^h$. The human contact map is defined using a 10~mm threshold,
{\small
\begin{equation}
C_{t,i}^{h}\!=\!\mathds{1}[d_{t,i}^{h}\!\le\!10\,\mathrm{mm}],\;
d_{t,i}^{h}\!=\!\min_{\mathbf{v}\in\mathcal{V}_t^h}
\|\mathbf{R}_t^{\mathrm{obj}}\mathbf{p}_i+\mathbf{t}_t^{\mathrm{obj}}-\mathbf{v}\|_2,
\end{equation}
}
The distance channel is obtained from the same nearest-surface distance field:
\begin{equation}
D_{t,i}^{h}=\mathrm{clip}(d_{t,i}^{h}/d_{\mathrm{clip}},0,1),
\end{equation}
where $d_{\mathrm{clip}}$ is the clipping radius used in preprocessing. Thus, $\mathbf C_h$ and $\mathbf D_h$ share the same MANO-derived geometric source during training and offline analysis, while inference uses only $\hat{\mathbf C}_{h}^{\mathrm{prop}}$ from the contact estimator. We define the human contact set as $C_h(t)=\{i\mid C_{t,i}^{h}=1\}$. To test whether this object-side signal is compatible with retargeted robot realizations, we compute a post-hoc robot contact set $C_r^m(t)$ from FK anchor points of the retargeted robot trajectory under the same 10~mm threshold. This robot set is used only for the diagnostic in Figure~\ref{fig:motivation}. Neighborhood contact coverage measures the proportion of robot contact points falling within a $\delta$-neighborhood of human contact regions:
\begin{equation}
    \mathrm{Coverage}_{\delta}^{m}
    =
    \frac{\sum_t | C_r^m(t) \cap \mathcal{N}_{\delta}(C_h(t)) |}
    {\sum_t | C_r^m(t) | + \epsilon},
\end{equation}
where $\mathcal{N}_{\delta}(C_h(t))$ uses Euclidean distance on object points. Figure~\ref{fig:motivation} (middle) reports the accumulated contact regions and compatibility curves. Across the three datasets, retargeted robot contacts largely fall near human-contacted object regions, while exact contact patterns vary by morphology. This supports a bounded claim, human object-surface contact provides a high-recall functional region for many robot realizations, but it does not prescribe identical robot contact points.

At inference, the contact prior is supplied as an estimated contact proposal rather than computed from fitted MANO geometry. We use a trained trajectory-conditioned temporal object-contact estimator as the proposal module for CP-Flow. Let $\mathbf e_s=f_{\mathrm{CLIP}}(s)$ be the text feature, $\rho_{\mathrm{obj}}=\max_i\|\mathbf p_i-\bar{\mathbf p}\|_2$ the object scale, $\bar{\mathbf P}_{\mathrm{obj}}=(\mathbf P_{\mathrm{obj}}-\bar{\mathbf p})/\rho_{\mathrm{obj}}$ the normalized object points, and $\mathbf o_{1:T}^{\mathrm{obj}}\in\mathbb{R}^{T\times7}$ the prescribed object trajectory. The estimator predicts object-surface contact probabilities for the 256-frame horizon,
\begin{equation}
\begin{aligned}
\hat{\mathbf C}_{h}^{\mathrm{prop}}
&= f_{\phi}^{\mathrm{contact}}(\bar{\mathbf P}_{\mathrm{obj}},\mathbf e_s,\rho_{\mathrm{obj}},\mathbf o_{1:T}^{\mathrm{obj}}),
\end{aligned}
\end{equation}
where $\hat{\mathbf C}_{h}^{\mathrm{prop}}\in[0,1]^{T\times1024}$ follows the temporal contact interface used by CP-Flow. The estimator is trained on the full DexYCB, OakInk, and GRAB contact-sequence corpus used by UniHand2Rob. The Contact Encoder receives $\mathbf G=\hat{\mathbf C}_{h}^{\mathrm{prop}}$ at inference, which keeps the proposal interface aligned with the CP-Flow condition above. For real-robot deployment, SAM~3D reconstructs the object geometry and pose from the first RGB observation before the estimator supplies $\mathbf G$. Architecture and evaluation details are given in the supplement.

\subsection{Shared Interaction Latent Learning}
\label{sec:shared_latent}

Shared Interaction Latent Learning corresponds to the left half of Figure~\ref{fig:overview}. This stage handles the incompatible joint spaces in Figure~\ref{fig:motivation} (left) by aligning demonstrations through their object-side interaction state. It builds a common interaction space from human motion, object motion, and object-surface contact, while leaving qpos reconstruction to separate robot decoders. Contact supervision comes from $\mathbf C_h$ and $\mathbf D_h$.

The HandVAE defines the reference interaction latent. $E_{\mathrm{hand}}$ processes MANO pose $\boldsymbol\theta_t \in \mathbb{R}^{48}$ and translation $\mathbf t_t^h \in \mathbb{R}^3$, $E_{\mathrm{object}}^{\mathrm{pose}}$ extracts object features from canonical points and object pose, and $E_{\mathrm{contact}}$ encodes $(\mathbf C_h,\mathbf D_h)$. A temporal Transformer produces the Gaussian latent $\mathbf{z}_t^{\mathrm{ref}}$. Decoders reconstruct MANO pose, object deltas, and human contact logits. Architectural details are in the supplement. The HandVAE objective is
{\small
\begin{multline}
\mathcal{L}_{\text{hand}} = \underbrace{\mathcal{L}_{\text{pose}} + \mathcal{L}_{\text{obj}} + \mathcal{L}_{\text{vel}}}_{\text{reconstruction}}
    + \lambda_c(\underbrace{\mathcal{L}_{\text{anchor}} + \mathcal{L}_{\text{obj\_contact}} + \mathcal{L}_{\text{dist}}}_{\text{human contact supervision}}) \\
+ \lambda_{\text{KL}} \sum_t D_{\text{KL}}(q(\mathbf{z}_t^{\mathrm{ref}}|\mathbf{x}) \| \mathcal{N}(0,I)),
\end{multline}
}
where $\mathcal{L}_{\text{pose}}$ covers MANO pose L1, translation, joint and vertex MPJPE. $\mathcal{L}_{\text{obj}}$ covers object rotation and translation. $\mathcal{L}_{\text{vel}}$ enforces temporal velocity consistency. Human contact supervision uses anchor BCE, object-point BCE, and contact-distance regression with MANO-derived targets.

For each robot morphology $m$, a separate RobotVAE maps retargeted qpos into the shared latent. The encoder $E_{\mathrm{robot}}^m$ takes only the normalized robot qpos sequence, and the decoder $D_{\mathrm{robot}}^m$ reconstructs qpos for morphology $m$. Since $\mathbf{z}_t^{\mathrm{ref}}$ already encodes object motion and contact, alignment transfers the object-centric interaction state without feeding $\mathbf O_{1:T}$ again to RobotVAE. The loss combines L1, cosine, and velocity-consistency terms,
{\small
\begin{equation}
\begin{aligned}
\mathcal{L}_{\text{align}}^m &= \|\boldsymbol{\mu}_t^{\mathrm{robot},m} - \mathbf{z}_t^{\mathrm{ref}}\|_1
    + \left(1 - \frac{\boldsymbol{\mu}_t^{\mathrm{robot},m} \cdot \mathbf{z}_t^{\mathrm{ref}}}{\|\boldsymbol{\mu}_t^{\mathrm{robot},m}\| \|\mathbf{z}_t^{\mathrm{ref}}\|}\right) \\
&\quad + \|\Delta\boldsymbol{\mu}_t^{\mathrm{robot},m} - \Delta\mathbf{z}_t^{\mathrm{ref}}\|_1.
\end{aligned}
\end{equation}
}

An FK-to-human-contact loss encourages robot FK endpoints to lie near human contact regions,
\begin{equation}
\mathcal{L}_{\text{fk-contact}}^m
= \frac{1}{TK} \sum_{t,k} w_{t,k}
  \bigl[-\log\bigl(C_{t,\pi_{\mathrm{obj}}(x_{t,k}^{m})}^{h} + \epsilon\bigr)\bigr],
\end{equation}
where $x_{t,k}^{m}$ is the $k$-th FK anchor, $\pi_{\mathrm{obj}}$ returns the nearest object-point index, and $w_{t,k}$ is a soft proximity weight. This loss scores robot FK anchors against human contact labels only. The full RobotVAE objective is
\begin{equation}
\begin{aligned}
\mathcal{L}_{\text{robot}}^m
&= \mathcal{L}_{\text{qpos}} + \lambda_a\mathcal{L}_{\text{align}}^m
   + \lambda_f(\mathcal{L}_{\text{fk\_ep}} + \mathcal{L}_{\text{fk-contact}}^m) \\
&\quad + \lambda_{\text{KL}} D_{\text{KL}}(q(\mathbf{z}_t^{\mathrm{robot}}|\mathbf{x}) \| \mathcal{N}(0,I)),
\end{aligned}
\end{equation}
with $\lambda_c{=}1.0$, $\lambda_a{=}0.1$, $\lambda_f{=}0.1$, $\lambda_{\text{KL}}{=}0.001$. The latent captures interaction identity. Each decoder captures embodiment identity.

\subsection{Contact-Proposal Guided Interaction Flow}
\label{sec:cpflow}

CP-Flow corresponds to the right half of Figure~\ref{fig:overview}. It addresses inference-time generation when no paired robot trajectory is available by generating a complete object-centric interaction latent sequence rather than robot-specific joint motion. Text, object, and contact encoders condition a temporal Transformer with frozen CLIP~\cite{radford2021learning} text features, canonical object points, prescribed object poses, and object-surface contact guidance. Morphology is not an input to CP-Flow. It is introduced only when the generated latent is decoded by $D_{\mathrm{robot}}^m$.

Training constructs linear probability paths $\mathbf{z}_\alpha=(1-\alpha)\mathbf{z}_0+\alpha\mathbf{z}_1$, where $\mathbf{z}_0\sim\mathcal{N}(0,I)$ and $\mathbf{z}_1$ is the full latent sequence from the frozen HandVAE. The flow matching objective is
\begin{equation}
    \mathcal{L}_{\mathrm{fm}} = \mathbb{E}_{\alpha,\mathbf{z}_0,\mathbf{z}_1} \left[\left\|v_\theta(\mathbf{z}_\alpha,\alpha\mid c)-(\mathbf{z}_1-\mathbf{z}_0)\right\|_2^2\right],
\end{equation}
where $c$ concatenates text, object pose/geometry, and contact-map guidance. During training, this guidance is the MANO-derived contact sequence. During inference, it is the proposal from the trained contact estimator described above:
\begin{equation}
\mathbf z_{1:T}^{\mathrm{int}} \sim p_\theta \bigl( \mathbf z_{1:T} \mid s, \bar{\mathbf P}_{\mathrm{obj}}, \rho_{\mathrm{obj}}, \mathbf o_{1:T}^{\mathrm{obj}}, \hat{\mathbf C}_{h}^{\mathrm{prop}} \bigr).
\end{equation}
After CP-Flow generates $\mathbf z_{1:T}^{\mathrm{int}}$, the selected decoder outputs $\hat{\mathbf q}_{1:T}^{m}=D_{\mathrm{robot}}^{m}(\mathbf z_{1:T}^{\mathrm{int}})$. Robot contact is then a consequence of FK, link geometry, and physical execution:
\begin{equation}
\hat{\mathbf C}_{1:T}^{m}
= \operatorname{Contact}( \operatorname{FK}_{m}(\hat{\mathbf q}_{1:T}^{m}), \mathbf P_{\mathrm{obj}} ).
\end{equation}
This quantity is used for analysis and evaluation, not as an input to the generator. The contact proposal guides the shared interaction latent, while each morphology-specific decoder realizes a feasible qpos trajectory according to its kinematics, joint limits, and link geometry.

\section{Experiments}
\label{sec:experiments}

\subsection{Experimental Setup}

\textbf{Datasets.} We construct DexOakGrab by unifying DexYCB~\cite{chao2021dexycb}, OakInk~\cite{yang2022oakink}, and GRAB~\cite{taheri2020grab}, yielding 2,754 sequences of length $T{=}256$. We adopt an 80/20 sequence-level split with seed 3407; dataset-specific preprocessing and split statistics are detailed in the supplementary material. Each sequence contains MANO parameters, object poses, 1024 canonical object points, action descriptions, and MANO-derived GT contact sequences with per-point distances. Predicted contact proposals are precomputed offline, while morphology-specific robot qpos trajectories are generated using DexRetargeting~\cite{qin2023anyteleop}.

\textbf{Metrics.} Following UniHM~\cite{zhang2026unihm}, we report Mean Per-Joint Position Error (MPJPE), Final Position Location Error (FPL), and Final Orientation Location Error (FOL). We additionally report Fr\'{e}chet Inception Distance (FID) between generated and GT latent sequences. Interaction Distance (ID) measures the average absolute distance from fingertip endpoints to the nearest object surface point,
\begin{equation}
\text{ID} = \frac{1}{T \cdot K} \sum_{t=1}^{T} \sum_{k=1}^{K} |d_{t,k}|,
\end{equation}
where $d_{t,k}$ is the signed endpoint-to-surface distance, $T{=}256$, and $K$ is the number of fingertip endpoints. Multi-morphology Contact Coverage (MCC,~\%) measures the fraction of robot contact points lying within a $\delta{=}10$~mm neighborhood of GT human contact regions. It evaluates whether morphology-specific robot contacts remain on the object regions supported by the human interaction. Human Contact Inclusion (HCI,~\%) measures the fraction of GT human contact anchors covered by robot contacts, evaluating how completely the intended human contact structure is preserved. MCC and HCI are complementary, MCC penalizes contacts outside the shared regions, whereas HCI penalizes missing human-supported regions. High values on both indicate accurate and complete contact transfer across morphologies. All contact metrics are computed against GT contact sequences, and trajectory and contact metrics are evaluated in the unified world frame. For physical execution, Success Rate (SR,~\%) counts SAPIEN rollouts in which the robot grasps, lifts, maintains a stable hold, and completes the task phase.

\textbf{Implementation.} HandVAE, each RobotVAE, and CP-Flow are trained for 10k, 60k, and 20k iterations with batch sizes of 128, 64, and 32, respectively. All use AdamW ($\mathrm{lr}{=}10^{-4}$), cosine annealing, and AMP on 2$\times$A100-40GB GPUs.

\textbf{Real-Robot Deployment.} We validate on a Unitree G1 with Inspire hand (6-DoF arm, 12-DoF hand, open-loop). Object geometry is recovered via SAM~3D~\cite{sam3dteam2025sam3d} from the first RGB observation. The reconstructed object and text are passed to the trained contact estimator. CP-Flow and the Inspire decoder then generate the qpos trajectory for execution. This validates the perception-to-realization pipeline on physical hardware.

\begin{table*}[t]
\centering
{\small
\setlength{\tabcolsep}{1mm}
\begin{tabular}{@{}llccccccc@{}}
\toprule
Dataset & Method & MPJPE$\downarrow$ & FOL$\downarrow$ & FPL$\downarrow$ & FID$\downarrow$ & ID$\downarrow$ & MCC$\uparrow$ & HCI$\uparrow$ \\
\midrule
\multirow{6}{*}{DexYCB}
& DiffH2O \cite{li2024diffh2o}     & 112.76\gstd{0.01} & 25.86\gstd{0.02} & 30.82\gstd{0.03} & 54.16\gstd{0.03} & 55.36\gstd{0.14} & 16.62\gstd{0.18} & 20.95\gstd{0.04} \\
& FlowMDM (Barquero et al.~\citeyear{barquero2024flowmdm}) & 70.75\gstd{0.02} & 19.14\gstd{0.01} & 18.95\gstd{0.03} & 24.42\gstd{0.01} & 52.73\gstd{0.21} & 22.23\gstd{0.28} & 21.91\gstd{0.07} \\
& MotionGPT3 \cite{zhu2025motiongpt3} & 83.07\gstd{0.09} & 24.24\gstd{0.08} & 20.55\gstd{0.03} & 36.21\gstd{0.13} & 48.40\gstd{0.24} & 24.40\gstd{0.08} & 21.14\gstd{0.08} \\
& LAD (Bauer et al.~\citeyear{bauer2025lad})          & 67.18\gstd{0.09} & \textbf{18.87}\gstd{0.03} & 18.91\gstd{0.03} & 23.70\gstd{0.07} & 52.65\gstd{0.18} & 22.76\gstd{0.12} & 21.93\gstd{0.08} \\
& UniHM \cite{zhang2026unihm}      & 82.39\gstd{0.01} & 31.50\gstd{0.00} & 23.23\gstd{0.00} & 58.64\gstd{0.01} & 74.16\gstd{0.15} & 22.83\gstd{0.19} & 23.22\gstd{0.11} \\
& Ours & \textbf{48.02}\gstd{0.03} & 23.60\gstd{0.04} & \textbf{16.47}\gstd{0.02} & \textbf{22.93}\gstd{0.05} & \textbf{16.93}\gstd{0.19} & \textbf{36.34}\gstd{0.16} & \textbf{31.32}\gstd{0.29} \\
\midrule
\multirow{6}{*}{GRAB}
& DiffH2O \cite{li2024diffh2o}     & 93.28\gstd{0.02} & 33.89\gstd{0.01} & 42.76\gstd{0.02} & 57.93\gstd{0.01} & 95.39\gstd{0.32} & 41.16\gstd{0.10} & 48.75\gstd{0.08} \\
& FlowMDM (Barquero et al.~\citeyear{barquero2024flowmdm}) & 72.75\gstd{0.01} & 28.82\gstd{0.00} & 29.07\gstd{0.02} & 37.15\gstd{0.01} & 58.53\gstd{0.26} & 45.50\gstd{0.06} & 35.34\gstd{0.07} \\
& MotionGPT3 \cite{zhu2025motiongpt3} & 85.23\gstd{0.12} & 32.81\gstd{0.05} & 44.02\gstd{0.05} & 54.53\gstd{0.12} & 49.54\gstd{0.31} & 48.75\gstd{0.39} & 48.96\gstd{0.21} \\
& LAD (Bauer et al.~\citeyear{bauer2025lad})          & 69.97\gstd{0.05} & 27.59\gstd{0.04} & 35.13\gstd{0.03} & \textbf{36.44}\gstd{0.09} & 74.00\gstd{0.28} & 47.95\gstd{0.28} & 49.10\gstd{0.35} \\
& UniHM \cite{zhang2026unihm}      & 74.60\gstd{0.01} & 58.17\gstd{0.01} & 44.14\gstd{0.00} & 66.68\gstd{0.03} & 52.40\gstd{0.16} & 51.00\gstd{0.08} & 55.65\gstd{0.04} \\
& Ours & \textbf{57.35}\gstd{0.05} & \textbf{24.98}\gstd{0.04} & \textbf{25.90}\gstd{0.03} & 39.02\gstd{0.09} & \textbf{21.71}\gstd{0.21} & \textbf{57.92}\gstd{0.14} & \textbf{64.09}\gstd{0.09} \\
\midrule
\multirow{6}{*}{OakInk}
& DiffH2O \cite{li2024diffh2o}     & 91.85\gstd{0.02} & 25.17\gstd{0.01} & 27.39\gstd{0.03} & 42.13\gstd{0.01} & 89.67\gstd{0.26} & 27.93\gstd{0.04} & 30.45\gstd{0.04} \\
& FlowMDM (Barquero et al.~\citeyear{barquero2024flowmdm}) & 67.18\gstd{0.02} & 19.28\gstd{0.01} & 18.98\gstd{0.03} & 23.31\gstd{0.01} & 68.00\gstd{0.16} & 32.69\gstd{0.10} & 31.81\gstd{0.08} \\
& MotionGPT3 \cite{zhu2025motiongpt3} & 83.97\gstd{0.09} & 26.22\gstd{0.10} & 20.69\gstd{0.06} & 41.25\gstd{0.25} & 61.89\gstd{0.29} & 27.52\gstd{0.06} & 30.32\gstd{0.06} \\
& LAD (Bauer et al.~\citeyear{bauer2025lad})          & 61.87\gstd{0.06} & \textbf{18.13}\gstd{0.03} & 15.49\gstd{0.03} & 21.20\gstd{0.03} & 69.37\gstd{0.32} & 30.36\gstd{0.08} & 30.49\gstd{0.03} \\
& UniHM \cite{zhang2026unihm}      & 72.39\gstd{0.00} & 43.58\gstd{0.01} & 23.24\gstd{0.00} & 23.11\gstd{0.01} & 66.98\gstd{0.24} & 32.44\gstd{0.07} & 32.15\gstd{0.07} \\
& Ours & \textbf{46.18}\gstd{0.05} & 19.12\gstd{0.05} & \textbf{15.31}\gstd{0.02} & \textbf{19.85}\gstd{0.06} & \textbf{20.51}\gstd{0.21} & \textbf{33.39}\gstd{0.12} & \textbf{40.04}\gstd{0.14} \\
\bottomrule
\end{tabular}
\par}
\caption{Cross-morphology generation on unseen DexYCB, GRAB, and OakInk splits. Results report mean $\pm$ standard deviation over three runs using the same object geometry and pose inputs. Best values are in bold.}
\label{tab:full_comparison}
\end{table*}

\begin{table}[t]
\centering
{\scriptsize
\setlength{\tabcolsep}{0.25mm}
\renewcommand{\arraystretch}{0.8}
\begin{tabular}{@{}lccccccc@{}}
\toprule
Variant & MPJPE$\downarrow$ & FOL$\downarrow$ & FPL$\downarrow$ & FID$\downarrow$ & ID$\downarrow$ & MCC$\uparrow$ & HCI$\uparrow$ \\
\midrule
Full model& \textbf{50.52}(03) & \textbf{22.57}(03) & 19.23(01) & 27.27(04) & 19.72(12) & \textbf{42.55}(08) & \textbf{45.15}(11) \\
\textminus{} contact     & 58.71(04) & 37.20(02) & 20.92(09) & 33.21(04) & 28.21(03) & 15.63(05) & 25.41(04) \\
\textminus{} obj latent  & 51.25(03) & 39.41(04) & 17.63(04) & \textbf{23.87}(08) & 16.91(11) & 21.24(07) & 29.82(11) \\
\textminus{} alignment   & 52.87(05) & 40.99(01) & 17.99(02) & 26.64(08) & 18.64(03) & 21.68(03) & 36.87(10) \\
\textminus{} KL prior    & 51.63(07) & 40.33(04) & \textbf{17.46}(05) & 24.82(12) & \textbf{16.73}(15) & 21.60(02) & 35.60(09) \\
\textminus{} CLIP        & 54.22(01) & 39.17(08) & 17.89(07) & 26.66(02) & 17.77(05) & 24.81(07) & 35.52(06) \\
GT contact & 45.62(07) & 19.93(05) & 18.23(04) & 28.07(08) & 15.40(05) & 48.95(13) & 50.33(17) \\
AeroHand        & 50.03(05) & 23.17(11) & 18.92(02) & 23.73(06) & 20.17(12) & 37.92(16) & 40.28(08) \\
\bottomrule
\end{tabular}
\par}
\caption{DexOakGrab ablation (three runs). 50.52(03) means 50.52 $\pm$ 0.03. Minus signs mark removals. Contact removal is the core ablation. GT contact gives the theoretical upper bound. Best means are bold.}
\label{tab:ablation}
\end{table}

\begin{table}[t]
\centering
{\small
\setlength{\tabcolsep}{1mm}
\begin{tabular}{@{}lccccccc@{}}
\toprule
& \multicolumn{7}{c}{Success Rate (\%) $\uparrow$} \\
& Allegro & Shadow & Ability & SVH & Inspire & LEAP & Avg \\
\midrule
UniHM & 63.33 & 66.67 & \textbf{73.33} & 53.33 & 63.33 & 46.67 & 61.11 \\
LAD & 56.67 & 63.33 & 50.00 & 56.67 & 56.67 & \textbf{53.33} & 56.11 \\
Ours & \textbf{80.00} & \textbf{76.67} & 66.67 & \textbf{63.33} & \textbf{76.67} & 50.00 & \textbf{68.89} \\
\bottomrule
\end{tabular}
\par}
\caption{Physical execution in SAPIEN. Success rate (\%) is computed over 30 test trajectories per morphology, with Avg reporting the mean over the six dexterous hands. Best values are in bold.}
\label{tab:sim_sr}
\vspace{-0.3cm}
\end{table}

\subsection{Comparison with State-of-the-Art Methods}

Table~\ref{tab:full_comparison} compares UniHand2Rob with recent methods for human motion generation, cross-embodiment action representation, and unified dexterous manipulation. All results are obtained on the same unseen splits of the three datasets using dataset-provided object geometries and poses. 
At inference, UniHand2Rob uses contact proposals predicted by the trained contact estimator. The baselines span pose-centric HOI generation, latent action modeling, and unified hand manipulation. The comparison evaluates trajectory fidelity and object-side interaction preservation after morphology-specific realization across six hand morphologies.

UniHand2Rob achieves the strongest contact-structure results across all three datasets. On DexYCB, MCC increases from 24.40\% (MotionGPT3) to 36.34\%, and HCI increases from 23.22\% (UniHM) to 31.32\%. On GRAB, UniHand2Rob reaches 57.92\% MCC and 64.09\% HCI, improving over UniHM by 6.92 and 8.44 absolute points. On OakInk, MCC is close to the strongest baseline (33.39\% vs.\ 32.69\%), while HCI increases from 32.15\% to 40.04\%. These gains show that the generated robot trajectories cover human-supported object regions more consistently.

The contact gains do not come from sacrificing motion fidelity. UniHand2Rob obtains the lowest MPJPE on DexYCB, GRAB, and OakInk (48.02, 57.35, and 46.18), reduces MPJPE by 18--29\% relative to LAD, and achieves the lowest FPL and ID on all three datasets. UniHand2Rob is slightly less competitive than LAD on FOL for DexYCB and OakInk. Since CP-Flow first generates a shared interaction latent that is subsequently decoded into morphology-specific qpos, small realization errors can accumulate toward the final frame and affect wrist/root orientation accuracy. LAD retains more direct pose information through its latent action modeling and therefore obtains lower FOL. LAD also achieves a lower FID on GRAB, indicating a closer match to the global motion distribution. Nevertheless, UniHand2Rob consistently obtains stronger MCC/HCI and lower ID, showing that its generated trajectories better preserve object-centric contact structure across morphologies.

The dataset-level results directly support the motivation in Figure~\ref{fig:motivation}. Joint trajectories differ across hand morphologies, but their object-side interaction structure can be shared. UniHand2Rob achieves the lowest ID while improving both MCC and HCI on DexYCB. It obtains the highest MCC and HCI on the more diverse GRAB sequences. On OakInk, it also achieves the best MCC with a substantial HCI gain. These results show that robot contacts remain within human-supported object regions and cover the intended contact anchors more completely. They validate our central insight that object motion and contact evolution provide shared structure for cross-morphology interaction generation.

\begin{figure*}[t]
\centering
\includegraphics[width=\textwidth]{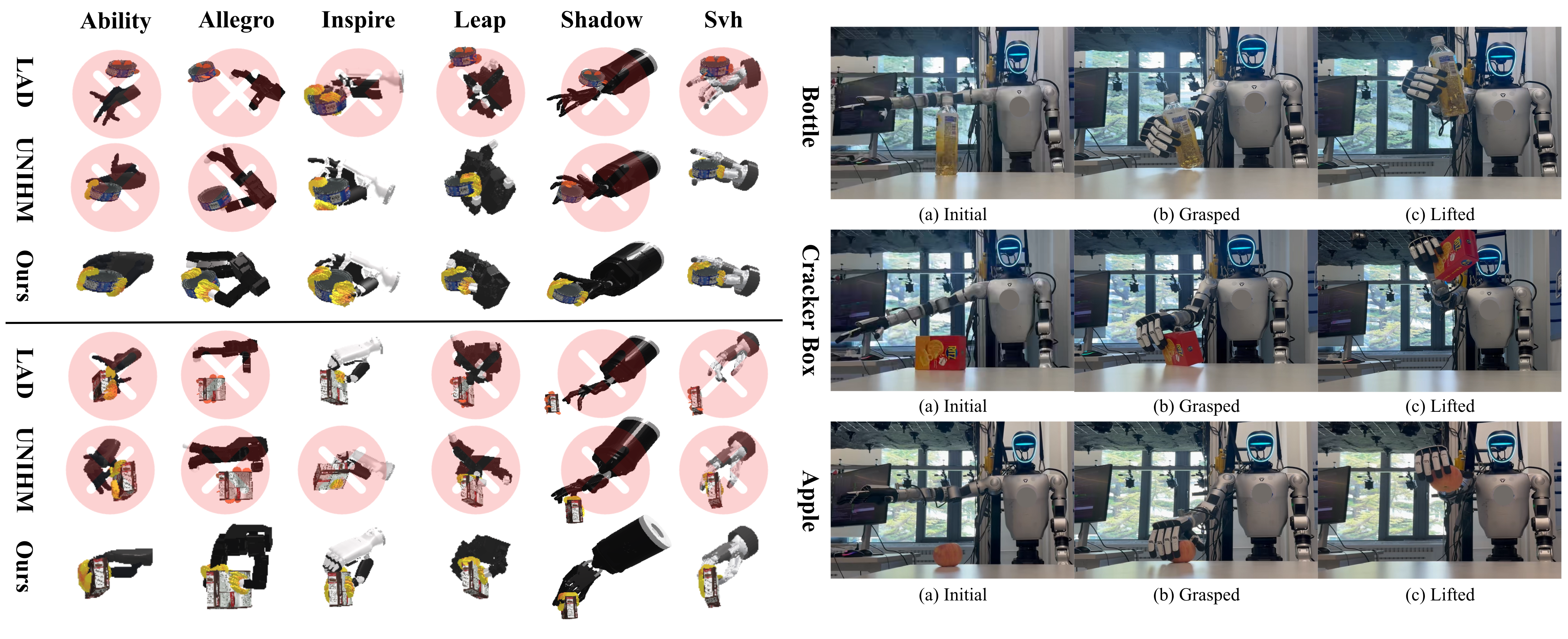}
\caption{Qualitative results. Left: LAD, UniHM, and UniHand2Rob at the same grasp frame for the same sequences across six dexterous hands, with contact regions overlaid (red backgrounds with crosses indicate failed grasps). Right: Real-robot validation of UniHand2Rob on Unitree G1, showing initial, grasped, and lifted states using qpos trajectories generated by our contact-guided latent-to-qpos interface.}
\label{fig:qualitative}
\end{figure*}

\subsection{Ablation Analysis}
\label{sec:ablation}

Table~\ref{tab:ablation} starts from the Full model and groups the remaining rows by the role each component plays in object-centric transfer. Object-centric interaction structure examines w/o contact and w/o obj latent, isolating contact guidance and object latent conditioning. Cross-morphology latent alignment examines w/o alignment, testing the shared latent link across qpos realizations. Conditional generation examines w/o KL prior and w/o CLIP, testing prior regularization and text conditioning. Proposal quality and morphology extension compares GT contact and AeroHand, corresponding to oracle contact and seventh-hand transfer.

\textbf{Object-centric interaction structure.}
Removing contact guidance causes the largest degradation, reducing MCC and HCI by $63.3\%$ and $43.7\%$, while increasing MPJPE, FID, and ID by $16.2\%$, $21.8\%$, and $43.1\%$. The coupled loss in motion fidelity and functional-region coverage shows that contact is not merely a surface-attraction constraint, its temporal evolution specifies where and when the interaction occurs. Object latent conditioning provides the complementary motion anchor. Removing it reduces MCC by $50.1\%$ and HCI by $34.0\%$, while increasing FOL by $74.6\%$. Together, object motion and contact evolution form the morphology-shared structure identified in our motivation.

\textbf{Cross-morphology latent alignment.}
Removing alignment reduces MCC by $49.0\%$ and increases FOL by $81.6\%$. Although this variant obtains lower FPL, FID, and ID, it preserves substantially less of the intended contact region. This discrepancy captures the limitation of pose-centric transfer: a hand can remain close to the object and match marginal trajectory statistics without realizing the correct interaction. Latent alignment therefore transfers interaction identity across human and robot trajectories, while each decoder retains the geometry- and kinematics-dependent qpos realization of its morphology.

\textbf{Conditional generation.}
The KL prior and CLIP conditioning organize the shared space for task-conditioned generation. Without the KL prior, FOL increases by $78.7\%$, while MCC and HCI decrease by $49.2\%$ and $21.2\%$. The lower FID or ID of this variant does not indicate a better interaction, because these metrics measure global distribution similarity or surface proximity without identifying the contacted functional region. Removing CLIP increases MPJPE by $7.3\%$ and FOL by $73.5\%$, while reducing MCC by $41.7\%$. Thus, object geometry and motion define the physical context, contact localizes the interaction, and text distinguishes the intended action within that context.

\textbf{Proposal quality and morphology extension.}
GT contact improves MCC and HCI by $15.0\%$ and $11.5\%$, while reducing MPJPE and ID by $9.7\%$ and $21.9\%$. The full model nevertheless retains $86.9\%$ of the oracle MCC and $89.7\%$ of its HCI, showing that the estimated proposal captures most of the transferable contact structure. AeroHand further evaluates a seventh morphology absent from the original shared-space training. With a new RobotVAE and only $5\mathrm{k}$ steps of CP-Flow adaptation, it retains $89.1\%$ of the full model's MCC and $89.2\%$ of its HCI, with MPJPE remaining within $1.0\%$ of the six-hand result. These results complete the evidence chain, the shared latent represents object-centric interaction rather than a particular hand configuration, and morphology-specific decoders realize this interaction in distinct joint spaces.

\subsection{Physical Execution in Simulation}
\label{sec:sim}

Table~\ref{tab:sim_sr} reports SAPIEN SR for PD-controlled replay across six morphologies. UniHand2Rob achieves the highest average SR (68.89\%), improving over UniHM and LAD by 7.78 and 12.78 points. It leads on Allegro, Shadow, SVH, and Inspire, with the largest gains on Allegro and Inspire. UniHM leads on Ability, and LAD leads on LEAP, indicating that residual morphology-specific dynamics still affect execution. The average gain shows that contact-guided latent generation better survives dynamics, where contact timing, fingertip clearance, and small object-pose errors accumulate during rollout.

\subsection{Qualitative Analysis}
\label{sec:qualitative}
Figure~\ref{fig:qualitative} provides complementary evidence at the generation and execution levels. In the frame-aligned comparison on the left, LAD and UniHM frequently produce displaced palms, incomplete finger closure, or contacts outside task-relevant object regions. UniHand2Rob maintains closer hand-object alignment and concentrates contact around consistent functional regions across all six morphologies, matching its higher MCC/HCI and lower ID. Because all methods are visualized at the same interaction frame, the comparison directly reflects their ability to preserve object-region interaction intent.

The right panel instantiates the same representation on a Unitree G1 with an Inspire hand. Starting from object geometry and pose estimated by SAM 3D, the contact estimator and CP-Flow generate an interaction trajectory that the Inspire decoder converts into executable qpos. The bottle, cracker-box, and apple sequences progress from approach to grasp and lift, demonstrating that the same latent-to-decoder interface extends from cross-morphology generation to perception-conditioned hardware execution.

\section{Conclusion}
We present UniHand2Rob, which addresses the mismatch between human and robot joint trajectories by modeling object motion and contact evolution preserved across morphologies. A shared object-centric interaction latent space is constructed by aligning human-object sequences with paired robot qpos trajectories. Complete interactions are generated in this space from text, object geometry, prescribed object motion, and contact proposals, then decoded into morphology-specific qpos trajectories. Experiments on DexYCB, OakInk, and GRAB, together with SAPIEN evaluation across six dexterous hands and Unitree G1 execution, demonstrate accurate, contact-preserving cross-morphology realization. Future work focuses on incorporating visual-tactile feedback and online object-state correction to enable robust closed-loop execution.

\section*{Acknowledgments}
This work was supported by the National Natural Science Foundation of China
under Grants 52674217 and U24A20265.

\bibliography{UniHand2Rob_CRC}
\end{document}